\documentclass[10pt,twocolumn,letterpaper]{article}

\usepackage[pagenumbers]{cvpr}

\usepackage{microtype}
\usepackage{graphicx}
\usepackage{booktabs}
\usepackage{multirow}
\usepackage{xcolor}
\usepackage{array}
\usepackage{colortbl}
\usepackage{stfloats}
\usepackage{tikz}
\usetikzlibrary{calc}
\newcommand{\cvprabstractgap}{9pt}

\AtBeginDocument{\captionsetup{skip=4pt}}
\makeatletter
\g@addto@macro\normalsize{%
  \setlength{\abovedisplayskip}{5pt plus 1pt minus 1pt}%
  \setlength{\belowdisplayskip}{5pt plus 1pt minus 1pt}%
  \setlength{\abovedisplayshortskip}{3pt plus 1pt}%
  \setlength{\belowdisplayshortskip}{3pt plus 1pt minus 1pt}%
}
\makeatother
\newcommand{\LQ}{\ensuremath{x_{\mathrm{LQ}}}}
\newcommand{\LQup}{\ensuremath{\tilde{x}_{\mathrm{LQ}}}}
\newcommand{\HR}{\ensuremath{x_{\mathrm{HQ}}}}
\newcommand{\SRone}{\ensuremath{\hat{x}_1}}
\newcommand{\SRtwo}{\ensuremath{\hat{x}_2}}
\newcommand{\method}{ReViseSR}

\makeatletter
\def\abstract{%
  \centerline{\large\bf Abstract}%
  \vspace*{\cvprabstractgap}\noindent\it\ignorespaces}

\def\cvprsection{\@startsection{section}{1}{\z@}%
  {-10pt plus -2pt minus -2pt}{4pt}{\large\bf}}
\makeatother

\definecolor{cvprblue}{rgb}{0.21,0.49,0.74}
\usepackage[pagebackref,breaklinks,colorlinks,allcolors=cvprblue]{hyperref}

\def\confName{CVPR}
\def\confYear{2027}

\title{ReViseSR: Revising Generative Real-World Super-Resolution Where It Fails}

\author{
Congyu Wang$^{1}$ \quad Long Sun$^{2}$ \quad Jiangxin Dong$^{1}$ \quad Jinshan Pan$^{1}$\\
$^{1}$School of Computer Science and Engineering, Nanjing University of Science and Technology\\
$^{2}$School of Artificial Intelligence and Robotics, Hunan University\\
{\tt \url{https://github.com/cywang22/ReViseSR}}
}

\begin{document}
\twocolumn[{%
\renewcommand\twocolumn[1][]{#1}%
\maketitle
\vspace{-1.8em}
\centering
\includegraphics[width=\linewidth]{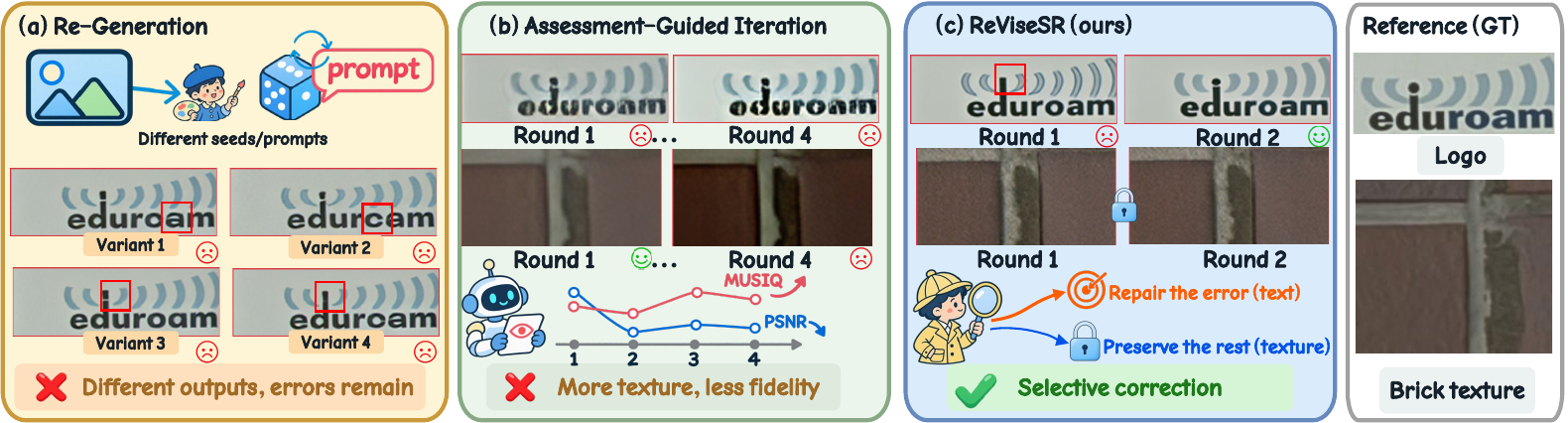}
\captionsetup{skip=4pt,hypcap=false}
\captionof{figure}{
    \textbf{Motivation for selective revision in generative Real-ISR.} In the shown example, \textbf{(a)}~re-generation produces different restorations but leaves local structural errors unresolved, while \textbf{(b)}~the displayed assessment-guided iterations modify initially faithful textures without correcting the logo. \textbf{(c)}~\method{} revises the existing restoration using candidate-dependent correction strengths, reducing the logo error while limiting changes to the brick region. Reference (GT) crops are shown for evaluation only.
}
\label{fig:overview}
\vspace{11pt}
}]

\begin{abstract}
Generative real-world image super-resolution can produce perceptually convincing restorations but may introduce localized hallucinations.
Repeated generation may leave the original errors unresolved while altering regions that have already been faithfully restored.
This motivates selective revision of an existing restoration.
However, identifying an unreliable region does not indicate whether a particular correction will improve it or how strongly that correction should be applied.
We therefore propose \method{}, a diagnostic-conditioned residual revision framework that decouples correction proposal from correction control.
Specifically, \method{} constructs a continuous risk field from discrepancies between the low-quality observation and the initial restoration, and obtains candidate velocity residuals via the same-state dual-branch evaluation.
An action-dependent controller then predicts spatially and temporally varying correction strengths based on the diagnosis, candidate residual, and its effect on observation consistency.
Short-rollout training and second-pass state adaptation handle revision-induced state shifts, while a reliable-region retention objective preserves faithful content.
Extensive evaluations demonstrate that \method{} improves reconstruction fidelity over the initial restoration and suppresses hallucinations.

\end{abstract}

\section{Introduction}
\label{sec:intro}
Real-world image super-resolution (Real-ISR) aims to recover high-quality (HQ) images from low-quality (LQ) observations.
Recent generative priors have substantially improved its perceptual quality~\cite{wang2024stablesr,lin2024diffbir,wu2024seesr,wu2024osediff,duan2025dit4sr}.
Yet perceptually convincing restorations may still contain fabricated character strokes, distorted thin structures, or unsupported textures~\cite{ren2025hallucinationscore,hu2026tgsr}.
Since such hallucinations typically affect only a small portion of an otherwise faithful restoration, simply resampling is undesirable: due to sampling stochasticity, it may alter already faithful regions without resolving the localized errors (\cref{fig:overview}(a)).
This motivates \emph{selective revision}, which aims to correct errors directly in an existing restoration while preserving its reliable content.

Existing methods improve restoration fidelity by guiding generation through input-aligned conditioning~\cite{chen2025faithdiff}, structure-aware guidance~\cite{li2025structsr}, and region-adaptive activation of generative priors~\cite{chen2026codsr}.
Although effective, these approaches act on input cues or estimated regional difficulty before or during sampling, whereas the failures of a stochastic generator become observable only in its output.
To address this limitation, assessment-driven methods incorporate restoration outcomes into subsequent decisions: RAR~\cite{chen2026rar} compares successive restorations to determine whether further refinement is needed, while reward-guided sampling evaluates prospective outcomes~\cite{kim2026lookahead}.
Despite this progress, an important question remains: \textbf{how strongly should a specific correction be applied at each spatial location and sampling step?}
An overall improvement in perceptual quality indicates neither whether a particular local error has been resolved (\cref{fig:overview}(b)) nor whether a candidate correction would reduce it.

This question is challenging because of the distinction between \emph{regional risk} and \emph{correction utility}.
Regional risk reflects the reliability of the current restoration, whereas correction utility depends on the effect of applying a specific candidate correction at the current state.
Under the same regional diagnosis, one candidate may reduce the error, another may overshoot, and yet another may replace one plausible fabrication with another.
Therefore, regional risk alone determines neither whether a candidate is beneficial nor how strongly it should be applied.
Effective selective revision thus requires separating correction \emph{proposal} from correction \emph{control}, where the control explicitly considers both the candidate and the current revision state.

Beyond candidate-dependent control, reliable revision should also account for the evolving sampling trajectory and preserve previously faithful content.
Applied corrections alter the latent states encountered at subsequent sampling steps, exposing a controller trained solely on the initial trajectory to a state distribution shift~\cite{ross2011dagger}.
Moreover, attention, subsequent sampling updates, and latent decoding can propagate local changes to surrounding regions, potentially disturbing content that the initial pass restored faithfully.
Although prior work on localized editing has studied content preservation under such interactions~\cite{simsar2025lime,mun2025ale,wang2026sredit}, restoration poses an additional challenge: \textbf{how can reliable content be identified from degraded observations and preserved throughout revision?}

To address these challenges, we propose \method{} (\textbf{Re}storation \textbf{vi}a \textbf{S}elf-\textbf{E}xamination for \textbf{S}uper-\textbf{R}esolution), a diagnostic-conditioned residual revision framework for generative Real-ISR (\cref{fig:method}).
Specifically, \method{} constructs a continuous risk field from the discrepancies between the LQ observation and the initial restoration, and evaluates a frozen baseline branch and a diagnostic-conditioned correction branch on the same latent state to isolate a candidate residual.
An action-dependent controller then predicts per-token, per-step correction strengths from the diagnosis, the current state, and the candidate itself; a local action-gain analysis shows why these strengths depend on the candidate.
To handle revision-induced state shifts, the controller is trained by HQ-supervised short rollouts on its own revision states, and second-pass state adaptation refits the correction branch to them.
A short-rollout retention objective further preserves reliable content during revision.
HQ images are used only for training; inference relies solely on the LQ observation and the initial restoration.
Experiments on RealSR, DRealSR, and ScreenSR demonstrate that \method{} improves restoration fidelity while maintaining competitive perceptual quality.
As a qualitative example, \cref{fig:overview}(c) shows that \method{} corrects the logo error while preserving the brick texture restored in the initial pass.

The main contributions are summarized as follows:
(i) We formulate selective revision for generative Real-ISR as \emph{diagnostic-conditioned residual revision} and introduce same-state dual-branch evaluation to isolate candidate velocity residuals;
(ii) We develop an \emph{action-dependent spatiotemporal controller} that predicts per-token, per-step correction strengths from the diagnosis and the candidate, motivated by a local action-gain analysis and trained by short rollouts on its own revision states;
(iii) We introduce \emph{second-pass state adaptation} and a \emph{short-rollout reliable-region retention objective} to mitigate correction-induced state distribution shift and preserve initially faithful content during multi-step revision.

\section{Related work}
\label{sec:related}
\noindent\textbf{Generative Real-ISR.}
Diffusion and flow priors~\cite{ho2020ddpm,song2021ddim,rombach2022high,podell2023sdxl,flux2024} have substantially advanced the realism of Real-ISR over regression- and GAN-based restorers~\cite{wang2018esrgan,liang2021swinir,wang2021realesrgan,safmn,zhang2021bsrgan} via degraded-image conditioning~\cite{wang2024stablesr,lin2024diffbir,wu2024seesr,yang2024pasd}, few-step sampling~\cite{wu2024osediff,sun2025pisasr,wang2024sinsr,yue2023resshift}, stronger or repurposed backbones~\cite{yu2024supir,duan2025dit4sr,yang2026realrestorer,chen2026foundirv2}, and vision-only models trained from scratch~\cite{wu2026vosr}.
However, this realism often introduces fabricated local structures~\cite{ren2025hallucinationscore,hu2026tgsr}, consistent with the perception--distortion trade-off~\cite{blau2018perception}.
Fidelity-oriented methods constrain restoration more selectively via input-aligned guidance~\cite{chen2025faithdiff}, structure-aware guidance~\cite{li2025structsr}, region-adaptive prior activation~\cite{chen2026codsr}, or latent residual refinement~\cite{kim2026fidesr}.
These methods primarily regulate how details are generated, whereas \method{} considers how a realized restoration should be revised according to the predicted effect of a candidate correction.

\noindent\textbf{Restoration assessment.}
Restoration assessment commonly relies on no-reference image quality metrics~\cite{mittal2013niqe,ke2021musiq,yang2022maniqa,wang2023clipiqa,chen2024topiq} and sampling-based uncertainty estimation~\cite{gal2016dropout,kou2024bayesdiff}.
RAR~\cite{chen2026rar} compares successive restorations through latent-space assessment to determine whether further refinement is warranted, while lookahead reward guidance~\cite{kim2026lookahead} steers sampling by scoring prospective samples with human-preference rewards.
However, these assessment-guided approaches do not directly address the spatially and temporally varying strength required for a specific residual correction to an already generated Real-ISR result.
Accordingly, \method{} predicts per-token, per-step correction strengths from the regional diagnosis, current state, and candidate residual.

\noindent\textbf{Trajectory-aware revision.}
Localized editing~\cite{lugmayr2022repaint,avrahami2022blended,avrahami2023blendedlatent,chen2026refineedit,wang2026careedit} confines where changes occur, but determines their strength solely from a given or estimated mask.
Classifier-free guidance and auto-guidance, including their spatially or noise-adaptive variants, modulate prediction differences~\cite{ho2022cfg,karras2024autoguidance,kynkaanniemi2024interval,wang2024cfgschedulers,shen2024spatialcfg,sadat2025apg}; our update $v_b+q_\sigma\odot\Delta v_\sigma$ (\cref{eq:native_revision}) shares this form, but standard guidance weights are agnostic to whether an update improves fidelity for a specific input.
Iterative revision changes subsequent latent states, potentially causing distribution mismatch and error accumulation~\cite{ning2024exposure,li2024errorprop,lei2026clover}; on-policy training counters such mismatch by learning on self-generated states~\cite{ross2011dagger,huang2025selfforcing}.
Revision must also preserve initially faithful content.
Content-preserving editing methods suppress spatial leakage~\cite{simsar2025lime,mun2025ale,wang2026sredit}.

These studies motivate a shift from assessing restoration quality alone to controlling specific correction actions. We follow this direction by separating residual proposal from candidate-dependent strength control and learning revision decisions on the states induced by previous corrections.

\section{Method}
\label{sec:method}

\begin{figure*}[t]
    \centering
    \includegraphics[width=\textwidth]{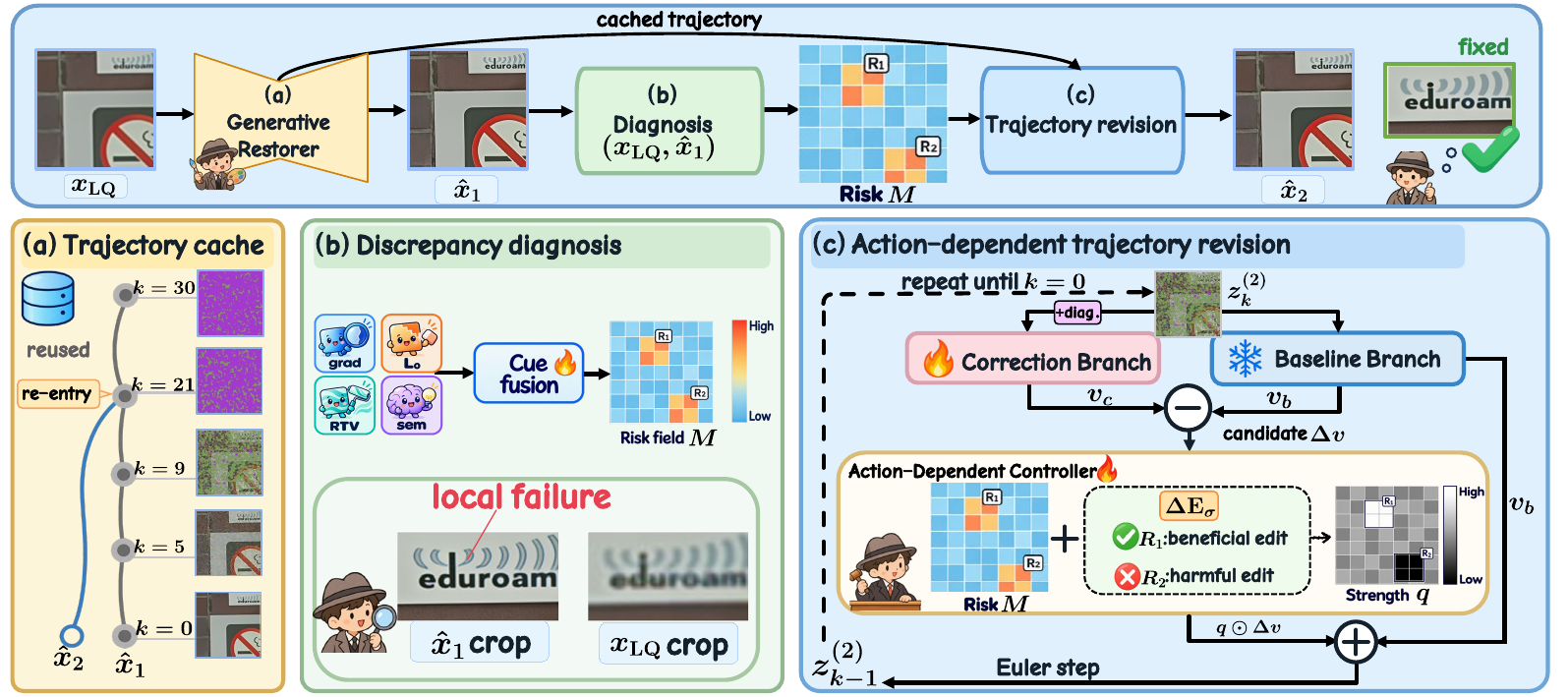}
    \caption{\textbf{Overview of \method{}.}
    (a)~The restorer produces $\SRone$ from $\LQ$ and caches its trajectory; revision re-enters it at $k_{\mathrm{rev}}$.
    (b)~Discrepancy cues between $\SRone$ and $\LQ$ are fused into a risk field $M$.
    (c)~At each step, the baseline and correction branches are evaluated on the same state, and the controller scales their difference $\Delta v_\sigma$ per token from $M$, the candidate, and its feedback $\Delta\mathbf E_\sigma$ ($R_1$, $R_2$: schematic).}
    \label{fig:method}
\end{figure*}
Given a degraded image $x_{\mathrm{LQ}}$, \method{} first produces a restoration $\SRone$ and then revises it along the restorer's sampling trajectory by decoupling correction proposal from strength control. A diagnostic-conditioned branch proposes a velocity residual, and a controller predicts how much of that residual to apply at each token and noise level. We introduce candidate construction in \cref{sec:diagnosis}, trajectory control in \cref{sec:revision}, and training on revision-induced states in \cref{sec:training}.

\textbf{Notation.} $\mathcal{E}$ and $\mathcal{D}$ denote the frozen VAE encoder and decoder, including latent scaling and packing.
The packed VAE latent $z\in\mathbb{R}^{H\times W\times d_z}$ contains $H\times W$ spatial tokens (indexed by $i$) with $d_z$ channels.
We denote the flow noise level at Euler step $k$ by $\sigma_k$, writing $z_k$ and $z_{\sigma_k}$ interchangeably.
Superscripts $(1)$ and $(2)$ distinguish the initial and revision passes.
Under the backbone's flow parameterization~\cite{lipman2023flow,liu2023rectified}, a velocity $v$ at $z_\sigma$ gives the clean-latent estimate
$\hat z_0=z_\sigma-\sigma v$.
The HQ image $\HR$ and its encoding $z_0^{\mathrm{GT}}=\mathcal E(\HR)$ are used only for training.

\subsection{Diagnostic-conditioned residual construction}
\label{sec:diagnosis}

\noindent\textbf{Initial restoration and trajectory caching.}
We adapt the Qwen-Image-2.1 image-editing backbone \cite{qwenimage21} to Real-ISR using a Base LoRA~\cite{hu2022lowrank} and freeze the resulting restorer $F_b$ during the subsequent revision learning stages (\cref{fig:method}(a)). An instruction $c$, derived from $x_{\mathrm{LQ}}$, and the input image form the block-causal prefix $[c;x_{\mathrm{LQ}}]$. Target tokens attend to this prefix without modifying it.
A $K$-step Euler pass produces $\SRone=\mathcal D(z_0^{(1)})$, caching its latent trajectory and re-encoded output:
\begin{equation}
\mathcal T_1=\{(z_k^{(1)},\sigma_k)\}_{k=0}^{K},
\qquad \hat z_1=\mathcal E(\SRone).
\label{eq:initial_cache}
\end{equation}
Revision resumes from $\mathcal T_1$, using $\hat z_1$ as a diagnostic condition and the cached states as preservation references (\cref{sec:training}).

\noindent\textbf{Discrepancy diagnosis.}
To detect local structures in $\SRone$ that are weakly supported by $\LQ$, we extract four complementary discrepancy cues on edge strength, texture, piecewise-smooth structure, and semantics:
\begin{equation}
\begin{aligned}
&E_{\mathrm{grad}}=\operatorname{Pool}\!\left(\big|\|\nabla\SRone\|-\|\nabla\LQup\|\big|\right),\\
&E_{\mathrm{rtv}}=\operatorname{Pool}\!\left(\big|\operatorname{RTV}(\SRone)-\operatorname{RTV}(\LQup)\big|\right),\\
&E_{L_0}=\operatorname{Pool}\!\left(\big|\mathcal S(\SRone)-\mathcal S(\LQup)\big|\right),\\
&E_{\mathrm{sem}}=1-\cos\!\left(\phi(\SRone),\phi(\LQup)\right),
\end{aligned}
\label{eq:cues}
\end{equation}
Here, $\LQup$ is the bicubic upsampling of $\LQ$ to the resolution of $\SRone$, $\operatorname{Pool}(\cdot)$ spatially averages onto the token grid, $\operatorname{RTV}(\cdot)$ is the relative total variation response \cite{xu2012rtv}, and $\mathcal S(\cdot)$ is $L_0$ smoothing \cite{xu2011l0}.
For the semantic cue, $\phi(\cdot)$ is the frozen vision encoder of the backbone's multimodal condition encoder (Qwen3-VL \cite{qwen3vl}), i.e., the same encoder that already processes $\LQ$ in the prefix; its patch features are resampled onto the token grid, and the cosine distance is taken per token.

After local mean--variance normalization, the cues are concatenated along the channel dimension to form $\mathbf E$, which is then processed by a lightweight convolutional head $h_\theta$ to produce a continuous risk field (see \cref{fig:method}(b)):
\begin{equation}
M=\operatorname{sigmoid}(h_\theta(\mathbf E)),
\quad M\in[0,1]^{H\times W}.
\label{eq:risk}
\end{equation}
During training, $h_\theta$ is supervised by $M^\star$, the token-pooled pixel error of $\SRone$ with respect to $\HR$, and is then frozen.
Rather than serving as a hard mask or direct gate, $M$ provides continuous spatial evidence to condition both the correction branch and the controller.

\noindent\textbf{Candidate construction at the current state.}
Although the risk field identifies potentially unreliable regions, it does not specify how these regions should be corrected; we therefore introduce a diagnostic-conditioned correction branch $F_c$.
Revision resumes from $z^{(2)}_{k_{\mathrm{rev}}}=z^{(1)}_{k_{\mathrm{rev}}}$, where $1\le k_{\mathrm{rev}}\le K$. At each revised state $z_\sigma^{(2)}$, we recompute the frozen baseline branch:
\begin{equation}
v_b=F_b(z_\sigma^{(2)},\sigma;[c;\LQ]),
\quad \hat z_{0,b}=z_\sigma^{(2)}-\sigma v_b.
\label{eq:base}
\end{equation}
Under the same state, noise level, backbone, Base LoRA, and prefix, $F_c$ further incorporates the diagnostic context into the target input:
\begin{equation}
\begin{aligned}
&\widetilde z_\sigma^{(2)}
 = z_\sigma^{(2)}+P_0([\hat z_1;M;\mathbf E;\gamma(\sigma)]),\\
&v_c=F_c(\widetilde z_\sigma^{(2)},\sigma;[c;\LQ]),
\end{aligned}
\label{eq:candidate}
\end{equation}
where $\gamma(\sigma)$ denotes a noise-level embedding broadcast across the spatial dimensions, and $P_0$ is a zero-initialized $1\times1$ projection that maps the input to the $d_z$ latent channels; $\widetilde z_\sigma^{(2)}$ is the conditioned target input of $F_c$, not a separate trajectory state.
To incorporate diagnostic information, $F_c$ augments the Base LoRA with an additional Correction LoRA applied to the linear layers along the target-token pathway.
Zero initialization~\cite{zhang2023controlnet} of both $P_0$ and Correction LoRA ensures that $F_c$ initially produces the same output as $F_b$.

Since both branches are queried at the same state, their difference, $\Delta v_\sigma=v_c-v_b$, reflects the change proposed by the correction branch rather than a difference between sampling states.
The correction branch is first trained on states from $\mathcal T_1$ to align $\sigma\Delta v_\sigma$ with $\hat z_{0,b}-z_0^{\mathrm{GT}}$, leaving spatial and temporal scaling to the controller (\cref{sec:revision}).

\subsection{Candidate-dependent feedback and revision}
\label{sec:revision}

\begin{figure}[t]
    \centering
    \includegraphics[width=\linewidth]{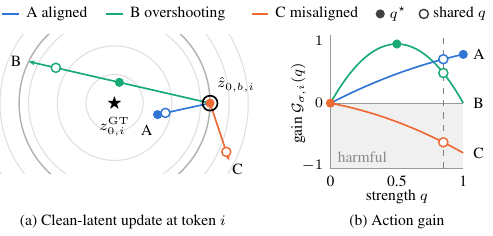}
    \caption{\textbf{Risk alone cannot set the strength.}
    At equal risk, optimal $q^\star$ (filled dots) fully
    applies A, partially applies B, and rejects C,
    while a shared risk-only $q$ (open dots) harms C.}
    \label{fig:action_gain}
\end{figure}

\noindent\textbf{Why revision strength should be candidate-dependent.}
To illustrate why revision strength should depend on the candidate correction, we analyze the reconstruction gain at a fixed trajectory state.
In clean-latent coordinates the candidate is $s_\sigma=\sigma\Delta v_\sigma$, and applying it at strength $q_i$ gives $\hat z_{0,b,i}-q_i s_{\sigma,i}$.
Let $a_{\sigma,i}=\hat z_{0,b,i}-z^{\mathrm{GT}}_{0,i}$ denote the baseline clean-latent error. The resulting reduction in squared error is
\begin{equation}
\begin{aligned}
\mathcal G_{\sigma,i}(q_i)
&=\|a_{\sigma,i}\|_2^2-\|a_{\sigma,i}-q_i s_{\sigma,i}\|_2^2\\
&=2q_i\langle a_{\sigma,i},s_{\sigma,i}\rangle-q_i^2\|s_{\sigma,i}\|_2^2.
\end{aligned}
\label{eq:action_gain}
\end{equation}
For $s_{\sigma,i}\neq0$, a numerically stabilized approximation to the optimal strength over
$[0,1]$ is given by
\begin{equation}
q^\star_{\sigma,i}=\operatorname{clip}\!\left(
\frac{\langle a_{\sigma,i},s_{\sigma,i}\rangle}{\|s_{\sigma,i}\|_2^2+\epsilon},\,0,\,1\right),
\label{eq:optimal_strength}
\end{equation}
with $\epsilon>0$ for numerical stability.
When $\langle a_{\sigma,i},s_{\sigma,i}\rangle\leq 0$, $q^\star_{\sigma,i}=0$, irrespective of the magnitude of the local risk $M_i$. Conversely, when $s_{\sigma,i}$ is aligned with $a_{\sigma,i}$ but its magnitude is excessive, an intermediate strength, $0<q^\star_{\sigma,i}<1$, attenuates the correction to prevent overshooting (\cref{fig:action_gain}).
However, directly regressing $q^\star_\sigma$ from first-pass states overlooks the cumulative effects of multi-step revision and yields lower fidelity than rollout-based training (\cref{tab:ablation_design}, rows (ii) and (iii)), which motivates training on revision-induced states (\cref{sec:training}).

\noindent\textbf{Feedback from the proposed correction.}
Although the risk field $M$ identifies potentially unreliable regions, it fails to assess whether a candidate correction has an appropriate direction and magnitude.
We therefore probe the full candidate by decoding
\begin{equation}
\begin{aligned}
&\hat x_b=\mathcal D(\hat z_{0,b}),
\quad \hat x_c=\mathcal D(\hat z_{0,b}-s_\sigma),\\
&\Delta\mathbf E_\sigma=\mathbf E(\hat x_c)-\mathbf E(\hat x_b),
\end{aligned}
\label{eq:feedback_from_correction}
\end{equation}
where $\mathbf E(x)$ denotes the cues of \cref{eq:cues} computed on $x$ in place of $\SRone$ and normalized with the statistics of ${\mathbf E=\mathbf E(\SRone)}$.
This probe measures how the full candidate alters consistency with the observed image, providing an inference-time proxy for whether the proposed residual suppresses or exacerbates discrepancy.

\noindent\textbf{Token-wise strength control.}
Given the diagnostic cues and candidate-dependent feedback, a lightweight convolutional controller $C_\psi$ predicts the revision strength for each spatial token:
\begin{equation}
\begin{aligned}
u_\sigma&=[M;\mathbf E;\hat z_{0,b};\hat z_1-\hat z_{0,b};
                 s_\sigma;\Delta\mathbf E_\sigma;\gamma(\sigma)],\\
g_\sigma&=\operatorname{sigmoid}(C_\psi(u_\sigma)),
\quad q_\sigma=\alpha g_\sigma.
\end{aligned}
\label{eq:controller}
\end{equation}
Each $g_{\sigma,i}$ is a scalar shared across latent channels, and $\odot$ denotes token-wise multiplication broadcast across channels.
The global revision scale $\alpha\in(0,1]$ adjusts the inference strength; controller training uses $\alpha=1$.
The effective strengths $q_\sigma$ modify the velocity and Euler transition:
\begin{equation}
\begin{aligned}
&v_\sigma=v_b+q_\sigma\odot\Delta v_\sigma,\\
&z_{k-1}^{(2)}=z_k^{(2)}+(\sigma_{k-1}-\sigma_k)v_{\sigma_k},\\
&\SRtwo=\mathcal D(z_0^{(2)}).
\end{aligned}
\label{eq:native_revision}
\end{equation}
Setting $q_\sigma=0$ globally reproduces the cached first-pass trajectory $\mathcal{T}_1$, while non-local coupling across subsequent transitions and decoding is regularized during training (\cref{sec:training}).

\subsection{Training on revision-induced states}
\label{sec:training}

\noindent\textbf{Rollout training on revision states.}
Since single-step gain prediction is myopic and the applied corrections shift subsequent trajectory states away from those in $\mathcal T_1$, we train $C_\psi$ through short rollouts on states induced by its own predictions.
$C_\psi$ is first warm-started by regressing its strengths onto $M^\star$ on states from $\mathcal T_1$, which initializes it as a risk-shaped gate.
At the start of each rollout-training epoch, we roll out the current controller ($\alpha=1$) with the correction branch frozen and collect the visited states into a second-pass cache $\mathcal T_2$.
Starting from a state $z_k^{(2)}$ sampled from $\mathcal T_2$, we unroll $n$ Euler steps with the predicted revision strengths, decode the final clean-latent estimate $\hat z^{(2)}_{0,k-n+1}$ (\cref{eq:retention}) into $\hat x_{\mathrm{roll}}$, and minimize the objective:
\begin{equation}
\mathcal L_{\mathrm{roll}}=
\mathrm{MSE}(\hat x_{\mathrm{roll}},\HR)
+\lambda_{\mathrm p}\mathrm{LPIPS}(\hat x_{\mathrm{roll}},\HR),
\label{eq:rollout_loss}
\end{equation}
where $\lambda_{\mathrm p}$ weights the LPIPS term~\cite{zhang2018lpips}. Gradients are propagated through the predicted strengths and Euler updates, using the input Jacobians of the frozen backbone and decoder. To manage memory, we employ gradient checkpointing and detach the controller inputs.
Unlike the warm-start target $M^\star$, rollout training scores the strengths by their outcome.

\noindent\textbf{Second-pass state adaptation.}
To alleviate the distribution mismatch between $\mathcal T_1$ (where $F_c$ is initially trained) and $\mathcal T_2$ (where it operates during the revision pass), we fine-tune the Correction LoRA on a mixture of states sampled from both caches, using the same residual objective and keeping the controller frozen.
After adapting $F_c$ to the revision-state distribution, we continue training the controller $C_\psi$ through rollout optimization, now with the retention loss below.

\noindent\textbf{Short-rollout reliable-region retention.}
Although the controller selectively modulates local corrections, attention interactions and subsequent solver steps may propagate their effects to already faithful regions, causing collateral drift that can be insufficiently penalized by global reconstruction objectives such as $\mathcal L_{\mathrm{roll}}$.
To explicitly preserve these reliable regions, let $\hat z^{(p)}_{0,k}$ denote the clean-latent estimate implied by the velocity applied at step $k$ of pass $p$.
For the revision pass, this estimate is computed with the revision strengths predicted from the current state $z_k^{(2)}$. For the first pass, the applied velocity is given by $(z^{(1)}_{k-1}-z^{(1)}_k)/(\sigma_{k-1}-\sigma_k)$, allowing $\hat z^{(1)}_{0,k}$ to be recovered directly from $\mathcal T_1$ without additional forward passes.
At the final step of an $n$-step rollout initialized from $z_k^{(2)}$, we constrain the revised clean-latent estimate to remain close to its first-pass counterpart over reliable tokens $\Omega$:
\begin{equation}
\mathcal L_{\mathrm{ret}}
=
\frac{1}{|\Omega|}
\left\|
m_\Omega \odot
\left(
\hat z^{(2)}_{0,k-n+1}
-
\hat z^{(1)}_{0,k-n+1}
\right)
\right\|_2^2,
\label{eq:retention}
\end{equation}
where $\odot$ is as in \cref{eq:native_revision}, $m_\Omega$ is the binary indicator mask of $\Omega$, comprising tokens with low first-pass reconstruction errors relative to $\HR$ during training.
The controller is optimized using the combined objective
$\mathcal L_{\mathrm{roll}}+\lambda_{\mathrm{ret}}\mathcal L_{\mathrm{ret}}$.
We set $\lambda_{\mathrm{ret}}$ based on training states such that the weighted retention loss $\lambda_{\mathrm{ret}}\mathcal L_{\mathrm{ret}}$ accounts for $10\%$ of $\mathcal L_{\mathrm{roll}}$.

\section{Experiments}
\label{sec:exp}

\subsection{Datasets and implementation details}
\label{sec:exp_setup}

\noindent\textbf{Training and testing datasets.}
We construct our training set from LSDIR~\cite{li2023lsdir} and NKUSR8K~\cite{duan2025dit4sr}, two high-resolution sources commonly used for training Real-ISR models~\cite{chen2025faithdiff,chen2026codsr,duan2025dit4sr}, and synthesize LQ images from HQ counterparts via the Real-ESRGAN degradation pipeline~\cite{wang2021realesrgan}.
Textual restoration instructions $c$ are extracted from LQ inputs using Qwen3-VL~\cite{qwen3vl}.
For selective revision, we partition the training pairs by source image into disjoint splits for residual-direction and controller rollout training (see the supplement).

We evaluate on three real-world paired benchmarks: RealSR~\cite{cai2019realsr}, DRealSR~\cite{wei2020drealsr}, and ScreenSR~\cite{wu2026vosr}.
ScreenSR is captured via a screen re-photography pipeline, providing sharper ground-truth references and more diverse structural content (e.g., text, UI, and natural scenes) than conventional camera-captured benchmarks.
For RealSR and DRealSR, we evaluate $\times 4$ super-resolution using $128\times 128$ LQ inputs and center-cropped $512\times 512$ HQ references; for ScreenSR, both LQ and HQ images are of size $512\times 512$ following~\cite{wu2026vosr}.

\noindent\textbf{Evaluation metrics.}
We report full-reference fidelity and perceptual metrics including PSNR, SSIM~\cite{wang2004ssim}, LPIPS~\cite{zhang2018lpips}, DISTS~\cite{ding2022dists}, and TOPIQ-FR~\cite{chen2024topiq}, alongside no-reference and distributional metrics MUSIQ~\cite{ke2021musiq}, PIQE~\cite{venkatanath2015piqe}, and FID~\cite{heusel2017fid}.
To assess structural fabrication, we also report VHA+~\cite{ryou2026vhavqabasedhallucinationassessment}, a learned approximation of VQA-based hallucination assessment evaluated against the HQ reference.

\noindent\textbf{Implementation details.}
Our implementation is built upon Qwen-Image-2.1~\cite{qwenimage21}.
We first train a rank-32 Base LoRA with velocity MSE and an RGB $L_2$ loss (weight $0.5$), then freeze it and train the rank-8 Correction LoRA, $h_\theta$, and $C_\psi$ following \cref{sec:diagnosis,sec:training}, all on two A800 GPUs. At inference, the first pass uses $K=30$ Euler steps, and revision re-enters it at $k_{\mathrm{rev}}=21$; further training, inference, and evaluation settings are in the supplement.

\subsection{Comparisons with the state of the art}
\label{sec:quantitative}

\providecommand{\ReViseBest}[1]{\textcolor{red}{\textbf{#1}}}
\providecommand{\ReViseSecond}[1]{\textcolor{blue}{\textbf{#1}}}
\providecommand{\ReViseHd}[1]{{\bfseries\begin{tabular}[c]{@{}c@{}}#1\end{tabular}}}
\providecommand{\ReViseDs}[1]{\multirow{9}{*}{\textbf{#1}}}
\providecommand{\ReViseCite}[1]{{\mdseries\,\cite{#1}}}
\begin{table*}[t]
\centering
\caption{\textbf{Quantitative comparison with state-of-the-art Real-ISR methods} on RealSR, DRealSR, and ScreenSR. \ReViseBest{Red} and \ReViseSecond{blue} mark the best and second-best results in each row; $\uparrow$/$\downarrow$: higher/lower is better. StrSR-Z/F refers to the Z-Image and FLUX implementations of StrSR.}
\label{tab:revise_sota_comparison}
\begingroup
\footnotesize
\setlength{\tabcolsep}{0pt}
\renewcommand{\arraystretch}{1.0}
\begin{tabular*}{\textwidth}{@{\extracolsep{\fill}}ll*{8}{c}>{\columncolor{gray!12}[2pt][2pt]}c@{}}
\toprule
\textbf{Dataset} & \textbf{Metric} & \ReViseHd{OSEDiff\ReViseCite{wu2024osediff}} & \ReViseHd{PiSA-SR\ReViseCite{sun2025pisasr}} & \ReViseHd{StrSR-F\ReViseCite{wang2026strsr}} & \ReViseHd{StrSR-Z\ReViseCite{wang2026strsr}} & \ReViseHd{FaithDiff\ReViseCite{chen2025faithdiff}} & \ReViseHd{DiT4SR\ReViseCite{duan2025dit4sr}} & \ReViseHd{VOSR\ReViseCite{wu2026vosr}} & \ReViseHd{ODTSR\ReViseCite{fang2026odtsr}} & \ReViseHd{Ours} \\
\midrule
\ReViseDs{RealSR} & PSNR$\uparrow$ & 25.15 & \ReViseSecond{25.50} & 22.83 & 21.71 & 25.29 & 23.33 & 25.23 & 25.07 & \ReViseBest{26.54} \\
 & SSIM$\uparrow$ & 0.7341 & \ReViseSecond{0.7417} & 0.7003 & 0.6514 & 0.7080 & 0.6580 & 0.7175 & 0.7361 & \ReViseBest{0.7562} \\
 & LPIPS$\downarrow$ & 0.2920 & 0.2672 & 0.2678 & 0.3157 & 0.2882 & 0.3230 & 0.2732 & \ReViseBest{0.2395} & \ReViseSecond{0.2621} \\
 & DISTS$\downarrow$ & 0.2127 & \ReViseSecond{0.2045} & 0.2107 & 0.2368 & 0.2107 & 0.2247 & 0.2054 & \ReViseBest{0.1893} & 0.2169 \\
 & TOPIQ-FR$\uparrow$ & 0.5060 & 0.5260 & 0.4901 & 0.4356 & 0.5112 & 0.4693 & 0.5044 & \ReViseSecond{0.5390} & \ReViseBest{0.5488} \\
 & MUSIQ$\uparrow$ & 69.09 & \ReViseSecond{70.14} & 68.18 & 65.95 & 68.72 & 68.21 & \ReViseBest{70.59} & 68.25 & 63.07 \\
 & PIQE$\downarrow$ & 30.39 & 33.05 & 28.42 & \ReViseSecond{27.54} & 30.46 & 31.05 & 44.36 & 33.01 & \ReViseBest{24.52} \\
 & VHA+$\downarrow$ & 1.0091 & 0.9283 & 0.8430 & 0.9789 & 0.9393 & 0.8421 & 0.8843 & \ReViseSecond{0.7797} & \ReViseBest{0.7041} \\
 & FID$\downarrow$ & 123.59 & 124.09 & 107.97 & 128.68 & 106.14 & 121.44 & 117.09 & \ReViseBest{101.49} & \ReViseSecond{104.89} \\
\midrule
\ReViseDs{DRealSR} & PSNR$\uparrow$ & 27.93 & \ReViseSecond{28.32} & 24.92 & 23.92 & 27.33 & 25.53 & 27.82 & 28.16 & \ReViseBest{28.86} \\
 & SSIM$\uparrow$ & \ReViseSecond{0.7836} & 0.7804 & 0.7241 & 0.6926 & 0.7075 & 0.6668 & 0.7427 & 0.7740 & \ReViseBest{0.7955} \\
 & LPIPS$\downarrow$ & 0.2966 & 0.2960 & 0.3072 & 0.3359 & 0.3534 & 0.3813 & 0.3259 & \ReViseBest{0.2591} & \ReViseSecond{0.2756} \\
 & DISTS$\downarrow$ & 0.2163 & 0.2169 & 0.2222 & 0.2388 & 0.2382 & 0.2516 & 0.2294 & \ReViseBest{0.1926} & \ReViseSecond{0.2133} \\
 & TOPIQ-FR$\uparrow$ & 0.5271 & 0.5292 & 0.4725 & 0.4560 & 0.4617 & 0.4366 & 0.4604 & \ReViseSecond{0.5425} & \ReViseBest{0.5443} \\
 & MUSIQ$\uparrow$ & 64.68 & \ReViseBest{66.10} & 63.74 & 60.87 & 65.90 & 65.69 & \ReViseSecond{66.03} & 62.86 & 57.79 \\
 & PIQE$\downarrow$ & 31.16 & 27.66 & \ReViseSecond{22.49} & 24.45 & 28.00 & 30.00 & 40.46 & 28.53 & \ReViseBest{21.83} \\
 & VHA+$\downarrow$ & 0.8159 & 0.7611 & 0.6307 & 0.8962 & 0.9021 & 0.8864 & 0.8188 & \ReViseSecond{0.6299} & \ReViseBest{0.5959} \\
 & FID$\downarrow$ & 135.36 & 130.43 & 127.58 & 145.28 & 150.19 & 162.45 & 158.73 & \ReViseSecond{121.95} & \ReViseBest{121.58} \\
\midrule
\ReViseDs{ScreenSR} & PSNR$\uparrow$ & 22.12 & 22.21 & 21.67 & 19.93 & \ReViseSecond{22.71} & 20.64 & 21.81 & 21.99 & \ReViseBest{25.20} \\
 & SSIM$\uparrow$ & 0.6303 & 0.6415 & \ReViseSecond{0.6889} & 0.5839 & 0.6333 & 0.5885 & 0.6182 & 0.6607 & \ReViseBest{0.7546} \\
 & LPIPS$\downarrow$ & 0.2302 & \ReViseSecond{0.1951} & 0.2019 & 0.2525 & 0.2113 & 0.2546 & 0.2198 & 0.1980 & \ReViseBest{0.1615} \\
 & DISTS$\downarrow$ & 0.1527 & 0.1385 & 0.1513 & 0.1609 & 0.1380 & 0.1591 & 0.1406 & \ReViseSecond{0.1331} & \ReViseBest{0.1175} \\
 & TOPIQ-FR$\uparrow$ & 0.5073 & 0.5753 & 0.5674 & 0.4476 & 0.5537 & 0.4845 & 0.5421 & \ReViseSecond{0.5785} & \ReViseBest{0.6719} \\
 & MUSIQ$\uparrow$ & 71.43 & \ReViseSecond{72.81} & 72.53 & 71.46 & 71.02 & 71.51 & 72.76 & \ReViseBest{73.68} & 69.38 \\
 & PIQE$\downarrow$ & 33.53 & \ReViseSecond{32.38} & 35.99 & 41.09 & 32.55 & 36.17 & 47.09 & 41.62 & \ReViseBest{31.84} \\
 & VHA+$\downarrow$ & 0.9643 & 0.8731 & \ReViseSecond{0.5965} & 0.9041 & 0.8616 & 0.8284 & 0.8317 & 0.7314 & \ReViseBest{0.5245} \\
 & FID$\downarrow$ & 74.96 & 63.64 & 69.77 & 79.31 & \ReViseSecond{60.93} & 78.60 & 63.13 & 64.24 & \ReViseBest{45.13} \\
\bottomrule
\end{tabular*}
\endgroup
\end{table*}

\noindent\textbf{Quantitative comparisons.}
\Cref{tab:revise_sota_comparison} compares \method{} against representative diffusion-based Real-ISR methods: OSEDiff~\cite{wu2024osediff}, PiSA-SR~\cite{sun2025pisasr}, VOSR~\cite{wu2026vosr}, FaithDiff~\cite{chen2025faithdiff}, DiT4SR~\cite{duan2025dit4sr}, ODTSR~\cite{fang2026odtsr}, and StrSR~\cite{wang2026strsr}.
Across all three benchmarks, \method{} achieves the highest PSNR, SSIM, and TOPIQ-FR, the best PIQE, and the lowest hallucination score (VHA+), while ranking first or second in FID; on RealSR it exceeds the second-best PSNR by $1.04$\,dB.
The gains are particularly pronounced on ScreenSR, which is rich in fine-grained text and structural layouts: \method{} ranks first on 8 out of 9 metrics, outperforming the second-best method by $+2.49$\,dB in PSNR and reducing LPIPS from $0.1951$ to $0.1615$.
\method{} achieves the best PIQE but lower MUSIQ scores. Notably, MUSIQ can assign high scores to spurious details and artifacts~\cite{chen2025srsr}. On RealSR and DRealSR, all competing methods exceed the MUSIQ scores of the HQ images, whereas \method{} achieves scores closest to the HQ values (see the supplement).
\providecommand{\ScreenSRPairAssetsRoot}{figures/screensr}

\newsavebox{\ScreenSRPairLabelBox}
\newsavebox{\ScreenSRPairTopBox}
\newsavebox{\ScreenSRPairBottomBox}
\newlength{\ScreenSRPairLabelHeight}
\newlength{\ScreenSRPairTileWidth}
\newlength{\ScreenSRPairTileHeight}
\newlength{\ScreenSRPairLQHeight}
\newlength{\ScreenSRPairTileStep}
\newlength{\ScreenSRPairRowStep}
\newcommand{\ScreenSRPairTile}[5]{%
  \node[anchor=north west,inner sep=0,outer sep=0] (compacttile#2)
    at ({\ScreenSRPairLQHeight+4pt+#4*\ScreenSRPairTileStep},
        {-#5*\ScreenSRPairRowStep})
    {\includegraphics[width=\ScreenSRPairTileWidth]{#1}};
  \node[anchor=north,inner sep=0,outer sep=0,
        font=\fontsize{7.4}{8.7}\selectfont]
    at ([yshift=-1.5pt]compacttile#2.south) {\strut (#2) #3};
}
\newcommand{\ScreenSRPair}[7]{%
  \begingroup
  \sbox{\ScreenSRPairLabelBox}{\fontsize{7.4}{8.7}\selectfont\strut LQ}%
  \setlength{\ScreenSRPairLabelHeight}{%
    \dimexpr\ht\ScreenSRPairLabelBox+\dp\ScreenSRPairLabelBox\relax}%
  \pgfmathsetmacro{\ScreenSRPairRatio}{#7/#6}%
  \pgfmathsetlength{\ScreenSRPairTileWidth}{%
    (\linewidth-\ScreenSRPairLabelHeight-13.5pt)/(4+2*\ScreenSRPairRatio)}%
  \pgfmathsetlength{\ScreenSRPairTileHeight}{#7/#6*\ScreenSRPairTileWidth}%
  \setlength{\ScreenSRPairLQHeight}{%
    \dimexpr2\ScreenSRPairTileHeight+1.5pt+\ScreenSRPairLabelHeight+2pt\relax}%
  \setlength{\ScreenSRPairTileStep}{\dimexpr\ScreenSRPairTileWidth+2pt\relax}%
  \setlength{\ScreenSRPairRowStep}{%
    \dimexpr\ScreenSRPairTileHeight+1.5pt+\ScreenSRPairLabelHeight+2pt\relax}%
  \begin{tikzpicture}
    \node[anchor=north west,inner sep=0,outer sep=0] (compactlq) at (0,0)
      {\includegraphics[width=\ScreenSRPairLQHeight]{\ScreenSRPairAssetsRoot/#1/full/LQ.png}};
    \begin{scope}[overlay,shift={(compactlq.south west)},
                  x={(\ScreenSRPairLQHeight,0pt)},
                  y={(0pt,\ScreenSRPairLQHeight)}]
      \draw[red,line width=0.8pt]
        ({#4/#2},{1-(#5+#7)/#3}) rectangle
        ({(#4+#6)/#2},{1-#5/#3});
    \end{scope}
    \node[anchor=north,inner sep=0,outer sep=0,
          font=\fontsize{7.4}{8.7}\selectfont]
      at ([yshift=-1.5pt]compactlq.south) {\strut LQ};
    \ScreenSRPairTile{\ScreenSRPairAssetsRoot/#1/crop/LR.png}{a}{LQ patch}{0}{0}
    \ScreenSRPairTile{\ScreenSRPairAssetsRoot/#1/crop/OSEDiff.png}{b}{OSEDiff~\cite{wu2024osediff}}{1}{0}
    \ScreenSRPairTile{\ScreenSRPairAssetsRoot/#1/crop/PiSA-SR.png}{c}{PiSA-SR~\cite{sun2025pisasr}}{2}{0}
    \ScreenSRPairTile{\ScreenSRPairAssetsRoot/#1/crop/StrSR-ZImage.png}{d}{StrSR-Z~\cite{wang2026strsr}}{3}{0}
    \ScreenSRPairTile{\ScreenSRPairAssetsRoot/#1/crop/FaithDiff.png}{e}{FaithDiff~\cite{chen2025faithdiff}}{0}{1}
    \ScreenSRPairTile{\ScreenSRPairAssetsRoot/#1/crop/DiT4SR_q.png}{f}{DiT4SR~\cite{duan2025dit4sr}}{1}{1}
    \ScreenSRPairTile{\ScreenSRPairAssetsRoot/#1/crop/ODTSR.png}{g}{ODTSR~\cite{fang2026odtsr}}{2}{1}
    \ScreenSRPairTile{\ScreenSRPairAssetsRoot/#1/crop/Zours.png}{h}{Ours}{3}{1}
  \end{tikzpicture}%
  \endgroup
}

\begin{figure*}[t]
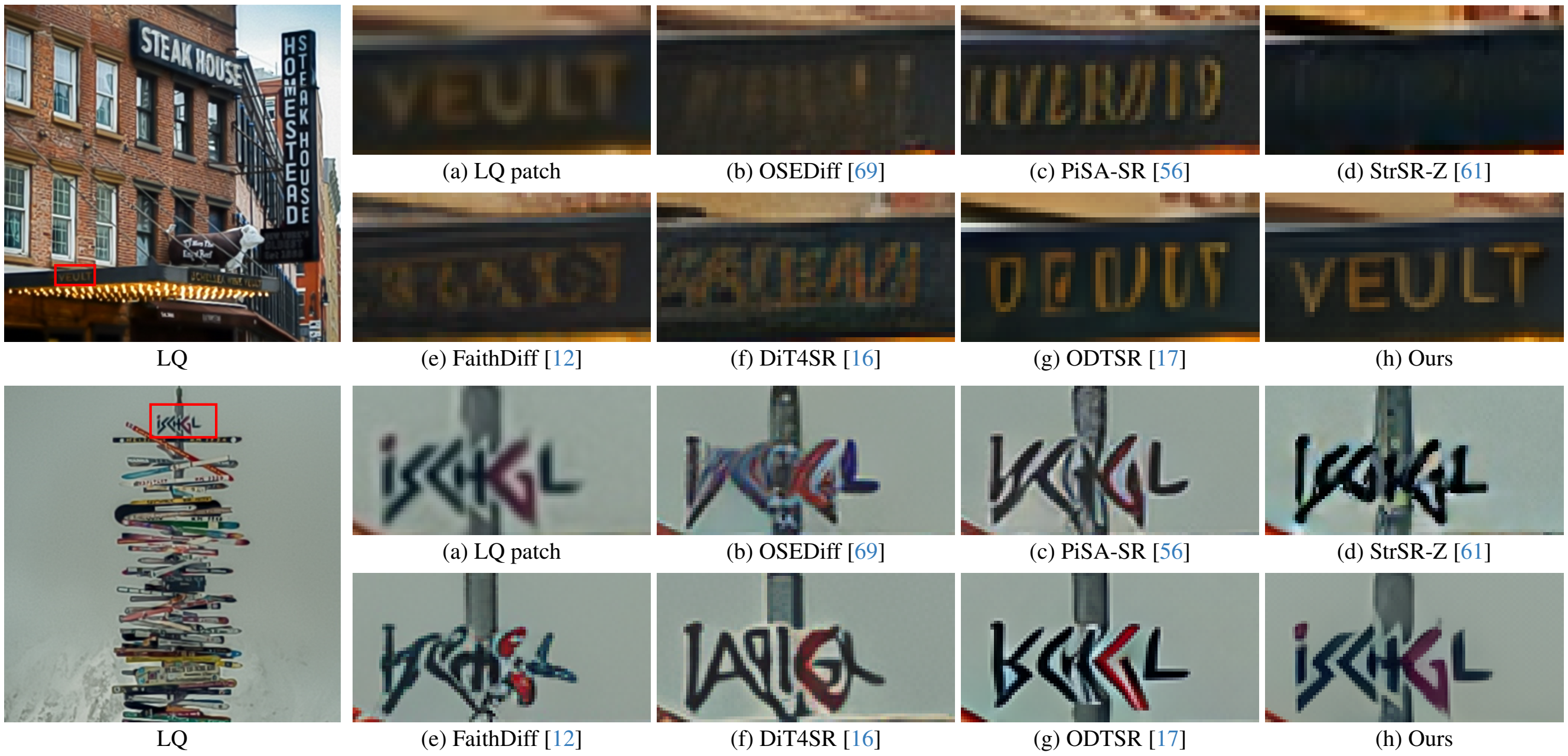

    \centering
    \sbox{\ScreenSRPairTopBox}{%
      \ScreenSRPair{ScreenSR003}{512}{512}{78}{396}{60}{30}}%
    \sbox{\ScreenSRPairBottomBox}{%
      \ScreenSRPair{ScreenSR121}{512}{512}{223}{28}{100}{50}}%
    \vbox{%
      \offinterlineskip
      \hbox{\usebox{\ScreenSRPairTopBox}}%
      \kern4pt
      \hbox{\usebox{\ScreenSRPairBottomBox}}%
    }%
    \caption{\textbf{Qualitative comparisons on ScreenSR} on small text (top) and a stylized logo (bottom).
    Red boxes in the LQ images mark the enlarged regions; (a) shows the corresponding LQ crop. Zoom in for details.}
    \label{fig:visual-screensr003-screensr121}
\end{figure*}

\noindent\textbf{Qualitative comparisons.}
\Cref{fig:visual-screensr003-screensr121} shows visual comparisons on two ScreenSR examples with small text and a stylized logo.
In the top example, the letters remain recognizable in the LQ patch (\cref{fig:visual-screensr003-screensr121}(a)), yet the competing methods either blur or erase them (\cref{fig:visual-screensr003-screensr121}(b) and (d)) or replace them with pseudo-characters (\cref{fig:visual-screensr003-screensr121}(c) and (e)--(g)). In contrast, \method{} recovers letters consistent with the LQ patch (\cref{fig:visual-screensr003-screensr121}(h)).
In the bottom example, the logo consists of thin, angled strokes with a colored element. OSEDiff and FaithDiff introduce color artifacts (\cref{fig:visual-screensr003-screensr121}(b) and (e)), StrSR-Z merges the strokes into thick black shapes (\cref{fig:visual-screensr003-screensr121}(d)), and PiSA-SR, DiT4SR, and ODTSR render sharp strokes in a different arrangement (\cref{fig:visual-screensr003-screensr121}(c), (f), and (g)). In contrast, \method{} preserves the stroke layout and color of the LQ patch (\cref{fig:visual-screensr003-screensr121}(h)).
More visual comparisons are in the supplement.

\subsection{Ablation studies and analysis}
\label{sec:ablation}
We investigate how post-hoc diagnosis, candidate construction, strength control, and revision-state training contribute to selective correction.
Besides PSNR, LPIPS, and FID, we report $D_P$, which measures deviation from the first-pass restoration $\SRone$ in reliable regions, analogous to background preservation in image editing~\cite{ju2024pnpinversion,simsar2025lime}; further ablations and the definition of $D_P$ are in the supplement.

\providecommand{\bestval}[1]{\textbf{#1}}
\begin{table*}[t]
\centering
\caption{\textbf{Effectiveness of each component on the test benchmarks.}
\textbf{Prop.}: dual-branch candidate $\Delta v_\sigma$ evaluated on the current state, applied at a constant strength in (b);
\textbf{Ctrl.}: rollout-trained controller $C_\psi$; \textbf{Adapt.}: second-pass state adaptation; \textbf{Ret.}: short-rollout reliable-region retention $\mathcal{L}_{\mathrm{ret}}$.
$D_P$: drift from $\SRone$ in reliable regions.
(a): first pass; \bestval{Bold} marks the best of (b)--(e) in each column.}
\label{tab:ablation_stepwise}
\small
\renewcommand{\arraystretch}{1.0}
\setlength{\tabcolsep}{0pt}
\begin{tabular*}{\textwidth}{@{\extracolsep{\fill}}ccccccccccccccccc@{}}
\toprule
& & & & & \multicolumn{4}{c}{RealSR} & \multicolumn{4}{c}{DRealSR} & \multicolumn{4}{c}{ScreenSR} \\
\cmidrule(lr){6-9}\cmidrule(lr){10-13}\cmidrule(l){14-17}
& Prop. & Ctrl. & Adapt. & Ret. & PSNR$\uparrow$ & LPIPS$\downarrow$ & FID$\downarrow$ & $D_P\downarrow$ & PSNR$\uparrow$ & LPIPS$\downarrow$ & FID$\downarrow$ & $D_P\downarrow$ & PSNR$\uparrow$ & LPIPS$\downarrow$ & FID$\downarrow$ & $D_P\downarrow$ \\
\midrule
(a) & & & & & 25.95 & 0.2640 & 103.07 & -- & 28.12 & 0.2845 & 122.69 & -- & 24.85 & 0.1626 & 44.80 & -- \\
\specialrule{\lightrulewidth}{1pt}{1pt}
(b) & \checkmark & & & & 26.44 & 0.2652 & 107.02 & 2.79 & 28.75 & 0.2802 & 127.06 & 2.72 & 25.25 & 0.1642 & 46.08 & 2.40 \\
(c) & \checkmark & \checkmark & & & \bestval{26.68} & 0.2698 & 110.69 & 3.87 & \bestval{29.11} & 0.2768 & 129.94 & 3.80 & \textbf{25.31} & 0.1688 & 46.84 & 3.10 \\
(d) & \checkmark & \checkmark & \checkmark & & 26.63 & 0.2675 & 105.90 & 4.26 & 29.06 & 0.2758 & 122.33 & 4.18 & 25.25 & 0.1663 & 45.74 & 3.77 \\
\rowcolor{gray!12}
\textbf{(e)} & \checkmark & \checkmark & \checkmark & \checkmark & 26.54 & \bestval{0.2621} & \bestval{104.89} & \bestval{2.23} & 28.86 & \bestval{0.2756} & \bestval{121.58} & \bestval{2.18} & 25.20 & \bestval{0.1615} & \bestval{45.13} & \bestval{1.96} \\
\bottomrule
\end{tabular*}
\end{table*}

\noindent\textbf{Overall component effectiveness.}
\Cref{tab:ablation_stepwise} evaluates the effect of each component.
Applying the candidate residual at a constant strength of $q_\sigma=0.1125$ (b) improves PSNR over the first pass by $0.49$, $0.63$, and $0.40$\,dB on RealSR, DRealSR, and ScreenSR.
The complete model (e) improves PSNR over the first pass by $0.59$, $0.74$, and $0.35$\,dB, respectively, and achieves the lowest LPIPS among the evaluated component configurations. However, the highest PSNR is obtained without state adaptation or retention, highlighting a trade-off between maximizing global reconstruction accuracy and limiting changes to initially reliable content.

\providecommand{\bestval}[1]{\textbf{#1}}
\begin{table}[t]
\centering
\caption{\textbf{Effectiveness of post-hoc discrepancy diagnosis.}
Top: error localization from $\LQ$ alone (prior) or from $\LQ$ and $\SRone$ (post-hoc).
Bottom: ablation of the cues of \cref{eq:cues} on ScreenSR; the last two rows differ only in the features used for the semantic cue.
$\Delta\mathrm{PSNR}_{\mathrm{err}}$: PSNR gain (dB) of the resulting revision inside the erroneous regions of $\SRone$. \bestval{Bold} marks the best value in each block.}
\label{tab:ablation_cues}
\small
\renewcommand{\arraystretch}{1.15}
\setlength{\tabcolsep}{1.6pt}
\begin{tabular}{lcccccc}
\toprule
Diagnosis input & \multicolumn{2}{c}{$\LQ$} & \multicolumn{2}{c}{$\SRone$} & IoU$\uparrow$ & AUPRC$\uparrow$ \\
\midrule
Prior prediction & \multicolumn{2}{c}{\checkmark} & \multicolumn{2}{c}{} & 0.17 & 0.50 \\
\rowcolor{gray!12}
\textbf{Post-hoc (ours)} & \multicolumn{2}{c}{\checkmark} & \multicolumn{2}{c}{\checkmark} & \bestval{0.38} & \bestval{0.70} \\
\midrule
Discrepancy cues & Grad & RTV & $L_0$ & Sem & IoU$\uparrow$ & $\Delta\text{PSNR}_{\text{err}}\uparrow$ \\
\midrule
Gradient only & \checkmark & & & & 0.23 & 1.02 \\
RTV only & & \checkmark & & & 0.28 & 1.10 \\
Semantic only & & & & \checkmark & 0.02 & 0.04 \\
w/o gradient & & \checkmark & \checkmark & \checkmark & 0.32 & 1.45 \\
All, DINOv2 feat. & \checkmark & \checkmark & \checkmark & \checkmark & 0.34 & 1.59 \\
\rowcolor{gray!12}
\textbf{All, backbone $\phi$ (ours)} & \checkmark & \checkmark & \checkmark & \checkmark & \bestval{0.38} & \bestval{1.68} \\
\bottomrule
\end{tabular}
\end{table}

\noindent\textbf{Effectiveness of post-hoc diagnosis.}
\Cref{tab:ablation_cues} (top) compares error localization from the LQ input alone with diagnosis conditioned on both the LQ input and the realized first-pass restoration. Incorporating $\SRone$ increases IoU (region overlap~\cite{xie2023desra}) from $0.17$ to $0.38$ and AUPRC (threshold-free ranking~\cite{blum2021fishyscapes}) from $0.50$ to $0.70$.
This supports evaluating the actual restoration rather than inferring its failures solely from the degraded input, since input difficulty does not uniquely determine where a particular generative output will be inaccurate.
The bottom part of the table ablates the discrepancy cues used for this diagnosis on ScreenSR.
None of the tested cues suffices alone: the gradient, RTV, and semantic cues reach IoUs of only $0.23$, $0.28$, and $0.02$ on their own, versus $0.38$ for the full set, and removing only the gradient cue already lowers IoU to $0.32$.
The semantic cue alone barely localizes errors, since a locally fabricated structure changes token-level semantic features little.
Using the backbone's encoder $\phi$ for the semantic cue also outperforms DINOv2~\cite{oquab2024dinov2} features ($0.38$ vs.\ $0.34$ IoU) without requiring an additional semantic encoder.

\providecommand{\abNo}{\textcolor{black!45}{$\times$}}
\providecommand{\bestval}[1]{\textbf{#1}}
\begin{table}[t]
\centering
\caption{\textbf{Ablation of revision strategies and strength control.}
Resampling regenerates the last $k_{\mathrm{rev}}$ steps from new noise.
Rows (i)--(iv) exclude state adaptation and retention.
S: same-state $\Delta v_\sigma$; L: learned strength $q_\sigma$; R: rollout training. PSNR$\uparrow$, $D_P\!\downarrow$;
\bestval{Bold} marks the lowest $D_P$ on each benchmark.}
\label{tab:ablation_design}
\footnotesize
\renewcommand{\arraystretch}{1.0}
\setlength{\tabcolsep}{2.2pt}
\begin{tabular}{@{}lccc@{\hspace{6pt}}cccccc@{}}
\toprule
& & & & \multicolumn{2}{c}{RealSR} & \multicolumn{2}{c}{DRealSR} & \multicolumn{2}{c}{ScreenSR} \\
\cmidrule(lr){5-6}\cmidrule(lr){7-8}\cmidrule(l){9-10}
& S & L & R & PSNR & $D_P$ & PSNR & $D_P$ & PSNR & $D_P$ \\
\midrule
Resampling, 2 seeds & & & & 26.09 & 5.75 & 28.26 & 6.01 & 24.88 & 5.19 \\
\midrule
(i) Constant                    & \checkmark & & & 26.44 & 2.79 & 28.75 & 2.72 & 25.25 & 2.40 \\
(ii) One-step $q^\star_\sigma$ target  & \checkmark & \checkmark & & 26.38 & 2.58 & 28.68 & 2.54 & 25.22 & 2.24 \\
(iii) Rollout                   & \checkmark & \checkmark & \checkmark & 26.68 & 3.87 & 29.11 & 3.80 & 25.31 & 3.10 \\
(iv) Cached baseline & & \checkmark & \checkmark & 26.50 & 4.22 & 28.85 & 4.14 & 24.91 & 3.63 \\
\midrule
\rowcolor{gray!12}
\textbf{\method{} (full)} & \checkmark & \checkmark & \checkmark & 26.54 & \bestval{2.23} & 28.86 & \bestval{2.18} & 25.20 & \bestval{1.96} \\
\bottomrule
\end{tabular}
\end{table}

\providecommand{\LsdirSixtyTwoRoot}{figures/revision_effect}

\begin{figure}[t]
  \centering
  \begin{minipage}[t]{0.24\linewidth}%
    \vspace{0pt}\centering
    \includegraphics[width=\linewidth]{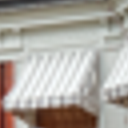}\par
    \vspace{2pt}{\scriptsize (a) LQ\par}%
  \end{minipage}%
  \hfill
  \begin{minipage}[t]{0.24\linewidth}%
    \vspace{0pt}\centering
    \includegraphics[width=\linewidth]{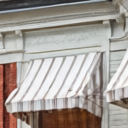}\par
    \vspace{2pt}{\scriptsize (b) First pass\par}%
  \end{minipage}%
  \hfill
  \begin{minipage}[t]{0.24\linewidth}%
    \vspace{0pt}\centering
    \includegraphics[width=\linewidth]{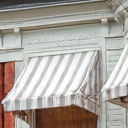}\par
    \vspace{2pt}{\scriptsize (c) \method{}\par}%
  \end{minipage}%
  \hfill
  \begin{minipage}[t]{0.24\linewidth}%
    \vspace{0pt}\centering
    \includegraphics[width=\linewidth]{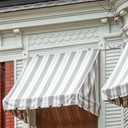}\par
    \vspace{2pt}{\scriptsize (d) GT\par}%
  \end{minipage}%
  \caption{\textbf{Effect of selective revision.} The first pass~(b) draws the gray bands of the awning as thin dark lines; revision~(c) restores them as broad gray bands, as in the GT image~(d), while the wooden door below changes less.}
  \label{fig:lsdir-0000062-crop}
\end{figure}

\noindent\textbf{Revision vs.\ resampling.}
\Cref{tab:ablation_design} compares selective revision with the two-seed resampling.
Resampling improves PSNR over the first pass by $0.14$, $0.14$, and $0.03$\,dB on RealSR, DRealSR, and ScreenSR, respectively, whereas \method{} improves it by $0.59$, $0.74$, and $0.35$\,dB.
Resampling also produces greater reliable-region drift, with $D_P$ values of $5.75$, $6.01$, and $5.19$, compared with $2.23$, $2.18$, and $1.96$ for \method{}.
Under the evaluated protocol, selective revision therefore provides both greater reconstruction gains and smaller changes to reliable content than resampling.
This comparison supports revising a realized restoration rather than relying on resampling alone to resolve its local errors.

\noindent\textbf{Strength control and rollout learning.}
Rows (i)--(iv) of \cref{tab:ablation_design} exclude second-pass state adaptation and retention, allowing us to examine candidate construction and controller training before introducing these components.
Compared with constant-strength revision (i), the controller trained to regress the one-step optimum $q^\star_\sigma$ (ii) produces slightly lower PSNR but smaller $D_P$ on all three benchmarks.
Learning a spatially varying strength therefore does not, by itself, improve every aspect of revision.

Training through short rollouts (iii) increases PSNR by $0.30$, $0.43$, and $0.09$\,dB over one-step supervision on RealSR, DRealSR, and ScreenSR, respectively.
Relative to constant-strength revision, the corresponding improvements are $0.24$, $0.36$, and $0.06$\,dB.
These results favor training that evaluates decoded multi-step outcomes on revision-induced states over the evaluated one-step regression configuration.
Nevertheless, rollout training also increases reliable-region drift by 29--50\%.
Its fidelity gains thus come at the cost of preservation, which motivates explicit retention.

\noindent\textbf{Importance of same-state candidate construction.}
Row (iv) of \cref{tab:ablation_design} reuses the cached first-pass baseline prediction instead of recomputing it at the current state. Relative to (iii), this reduces PSNR by $0.18$, $0.26$, and $0.40$\,dB on RealSR, DRealSR, and ScreenSR, respectively, and increases $D_P$ by $9$--$17\%$. This supports recomputing the baseline on the revision trajectory: a cached prediction mixes the proposed correction with differences between trajectory states.

\noindent\textbf{Second-pass state adaptation.}
Adapting the correction branch to revision-induced states (\cref{tab:ablation_stepwise}(c,\,d)) lowers FID by $4.79$, $7.61$, and $1.10$ on RealSR, DRealSR, and ScreenSR, while PSNR decreases by at most $0.06$\,dB, consistent with the benefit of adapting the branch to states encountered during revision. However, $D_P$ increases on all three benchmarks (by $10$--$22\%$), showing that improved distributional quality does not imply better preservation of reliable regions.

\noindent\textbf{Reliable-region retention.}
Continuing controller training with the retention objective (\cref{tab:ablation_stepwise}(d,\,e)) reduces $D_P$ by about $48\%$ on every benchmark (e.g., from $4.26$ to $2.23$ on RealSR) and lowers LPIPS and FID, at a PSNR cost of $0.09$, $0.20$, and $0.05$\,dB, respectively. The complete model thus achieves the lowest $D_P$, LPIPS, and FID among the revised configurations, although its FID remains slightly higher than that of the first pass on RealSR and ScreenSR. In \cref{fig:lsdir-0000062-crop}, revision restores the awning’s broad gray bands while making smaller changes to the wooden door below.

\section{Conclusion}
\label{sec:conclusion}

We presented \method{}, a diagnostic-conditioned residual revision framework that selectively corrects local failures in generative Real-ISR while preserving faithful content from the first pass.
Built on the insight that risk is a property of a region whereas utility is a property of the region--action pair, \method{} decouples proposing a correction from controlling its strength.
Post-hoc discrepancy diagnosis and evaluation of two branches on the same state isolate a candidate velocity residual along the cached sampling trajectory, while an action-dependent spatiotemporal controller, trained by short rollouts on the states its own revision visits, predicts a strength for every step and token; second-pass state adaptation refits the correction branch to these states, and reliable-region retention limits the drift that revision induces in reliable content.
Experiments on three real-world benchmarks show that \method{} suppresses local hallucinations and improves structural fidelity while maintaining competitive perceptual quality.

{
    \small
    \bibliographystyle{ieeenat_fullname}
    \bibliography{main}
}

\clearpage
\onecolumn
\appendix
\renewcommand{\thesection}{\Alph{section}}
\setcounter{figure}{0}
\renewcommand{\thefigure}{A\arabic{figure}}
\renewcommand{\theHfigure}{A\arabic{figure}}
\renewcommand{\topfraction}{.95}
\renewcommand{\textfraction}{.05}
\renewcommand{\floatpagefraction}{.8}

\section*{More Visual Results}
\label{sec:more_visual_results}

\Cref{fig:supp_visual_first,fig:supp_visual_canon} compare \method{} with the methods in \cref{tab:revise_sota_comparison} on ScreenSR~\cite{wu2026vosr} and RealSR~\cite{cai2019realsr}, respectively, following the layout of \cref{fig:visual-screensr003-screensr121}.
\Cref{fig:supp_visual_drealsr_realphoto} presents examples from DRealSR~\cite{wei2020drealsr} (top) and RealPhoto60~\cite{yu2024supir} (bottom).
\Cref{fig:supp_visual_huawei_1124} presents examples of real-world smartphone photographs.

\begingroup
\providecommand{\ReViseAppendixAssetsRoot}{figures/appendix}
\newenvironment{supplementdisplay}[1]{%
  \begin{figure}[!htbp]\centering
  \begin{minipage}{.85\linewidth}\centering
}{\end{minipage}\end{figure}}

%

\providecommand{\ReViseAppendixAssetsRoot}{sec/images}
\providecommand{\ReViseAppendixPageBreak}{}


\expandafter\def\csname ReViseAppendixFolder@Image__034\endcsname{034_crop1}
\expandafter\def\csname ReViseAppendixFolder@049\endcsname{049_crop1}
\expandafter\def\csname ReViseAppendixFolder@070\endcsname{070_crop2}
\expandafter\def\csname ReViseAppendixFolder@Canon_010_LR4\endcsname{Canon_010_LR4_crop1}
\expandafter\def\csname ReViseAppendixFolder@Canon_045_LR4\endcsname{Canon_045_LR4_crop1}
\expandafter\def\csname ReViseAppendixFolder@Canon_048_LR4\endcsname{Canon_048_LR4_crop1}
\expandafter\def\csname ReViseAppendixFolder@DrealSR__sony_49_x1\endcsname{sony_49_x1_crop1}
\expandafter\def\csname ReViseAppendixFolder@Huawei_case63_r03_c05\endcsname{Huawei_case63_r03_c05_20261124_133023_019095_69408b}
\expandafter\def\csname ReViseAppendixFolder@RealPhoto60_06\endcsname{RealPhoto60_06_20261124_172331_195419_abb95e}
\expandafter\def\csname ReViseAppendixFolder@1124_02\endcsname{1124_02_20261124_175918_323738_1d848e}

\newcommand{\ReViseAppendixFolder}[1]{%
  \csname ReViseAppendixFolder@#1\endcsname
}


\expandafter\def\csname ReViseAppendixGTFirst@Image__034\endcsname{}
\expandafter\def\csname ReViseAppendixGTFirst@049\endcsname{}
\expandafter\def\csname ReViseAppendixGTFirst@Canon_010_LR4\endcsname{}
\expandafter\def\csname ReViseAppendixGTFirst@Canon_045_LR4\endcsname{}
\expandafter\def\csname ReViseAppendixGTFirst@DrealSR__sony_49_x1\endcsname{}


\newsavebox{\ReViseAppendixLabelBox}
\newsavebox{\ReViseAppendixTopBox}
\newsavebox{\ReViseAppendixBottomBox}

\newlength{\ReViseAppendixLabelHeight}
\newlength{\ReViseAppendixTileWidth}
\newlength{\ReViseAppendixTileHeight}
\newlength{\ReViseAppendixLQHeight}
\newlength{\ReViseAppendixTileStep}
\newlength{\ReViseAppendixRowStep}

%

\newcommand{\ReViseAppendixTile}[5]{%
  \node[
    anchor=north west,
    inner sep=0pt,
    outer sep=0pt,
    minimum width=\ReViseAppendixTileWidth,
    minimum height=\ReViseAppendixTileHeight
  ] (compacttile#2)
    at (
      {\ReViseAppendixLQHeight
        +4pt
        +#4*\ReViseAppendixTileStep},
      {-#5*\ReViseAppendixRowStep}
    )
    {%
      \includegraphics[
        width=\ReViseAppendixTileWidth,
        height=\ReViseAppendixTileHeight,
        keepaspectratio
      ]{#1}%
    };

  \node[
    anchor=north,
    inner sep=0pt,
    outer sep=0pt,
    font=\fontsize{7.4}{8.7}\selectfont
  ]
    at ([yshift=-1.5pt]compacttile#2.south)
    {\strut (#2) #3};
}

%
%

\newcommand{\ReViseAppendix}[8]{%
  \begingroup

  \sbox{\ReViseAppendixLabelBox}{%
    \fontsize{7.4}{8.7}\selectfont
    \strut LQ%
  }%

  \setlength{\ReViseAppendixLabelHeight}{%
    \dimexpr
      \ht\ReViseAppendixLabelBox
      +\dp\ReViseAppendixLabelBox
    \relax
  }%

  %
  %
  \setlength{\ReViseAppendixTileWidth}{%
    \dimexpr
      (\linewidth
      -\ReViseAppendixLabelHeight
      -13.5pt)/6
    \relax
  }%

  \setlength{\ReViseAppendixTileHeight}{%
    \ReViseAppendixTileWidth
  }%

  \setlength{\ReViseAppendixTileStep}{%
    \dimexpr
      \ReViseAppendixTileWidth+2pt
    \relax
  }%

  \setlength{\ReViseAppendixRowStep}{%
    \dimexpr
      \ReViseAppendixTileHeight
      +\ReViseAppendixLabelHeight
      +3.5pt
    \relax
  }%

  \setlength{\ReViseAppendixLQHeight}{%
    \dimexpr
      \ReViseAppendixRowStep
      +\ReViseAppendixTileHeight
    \relax
  }%

  \begin{tikzpicture}


    \node[
      anchor=north west,
      inner sep=0pt,
      outer sep=0pt
    ] (compactlq)
      at (0,0)
      {%
        \includegraphics[
          width=\ReViseAppendixLQHeight,
          height=\ReViseAppendixLQHeight,
          keepaspectratio
        ]{%
          \ReViseAppendixAssetsRoot/%
          \ReViseAppendixFolder{#1}/full/LQ.jpg%
        }%
      };

    \pgfmathsetlengthmacro{\ReViseAppendixImageWidth}{min(1,#3/#4)*\ReViseAppendixLQHeight}
    \pgfmathsetlengthmacro{\ReViseAppendixImageHeight}{min(1,#4/#3)*\ReViseAppendixLQHeight}
    \begin{scope}[
      overlay,
      shift={(compactlq.south west)},
      x={(\ReViseAppendixImageWidth,0pt)},
      y={(0pt,\ReViseAppendixImageHeight)}
    ]
      \draw[red,line width=0.8pt]
        ({#5/#3},{1-(#6+#8)/#4})
        rectangle
        ({(#5+#7)/#3},{1-#6/#4});
    \end{scope}

    \node[
      anchor=north,
      inner sep=0pt,
      outer sep=0pt,
      font=\fontsize{7.4}{8.7}\selectfont
    ]
      at ([yshift=-1.5pt]compactlq.south)
      {\strut LQ};


    \ifcsname ReViseAppendixGTFirst@#1\endcsname
      \ReViseAppendixTile
        {\ReViseAppendixAssetsRoot/\ReViseAppendixFolder{#1}/crop/GT.png}
        {a}{GT patch}{0}{0}
    \else
      \ReViseAppendixTile
        {\ReViseAppendixAssetsRoot/\ReViseAppendixFolder{#1}/crop/LR.png}
        {a}{LQ patch}{0}{0}
    \fi

    \ReViseAppendixTile
      {\ReViseAppendixAssetsRoot/\ReViseAppendixFolder{#1}/crop/OSEDiff.png}
      {b}{OSEDiff~\cite{wu2024osediff}}{1}{0}

    \ReViseAppendixTile
      {\ReViseAppendixAssetsRoot/\ReViseAppendixFolder{#1}/crop/PiSA-SR.png}
      {c}{PiSA-SR~\cite{sun2025pisasr}}{2}{0}

    \ReViseAppendixTile
      {\ReViseAppendixAssetsRoot/\ReViseAppendixFolder{#1}/crop/StrSR-ZImage.png}
      {d}{StrSR-Z~\cite{wang2026strsr}}{3}{0}


    \ReViseAppendixTile
      {\ReViseAppendixAssetsRoot/\ReViseAppendixFolder{#1}/crop/FaithDiff.png}
      {e}{FaithDiff~\cite{chen2025faithdiff}}{0}{1}

    \ReViseAppendixTile
      {\ReViseAppendixAssetsRoot/\ReViseAppendixFolder{#1}/crop/DiT4SR_q.png}
      {f}{DiT4SR~\cite{duan2025dit4sr}}{1}{1}

    \ReViseAppendixTile
      {\ReViseAppendixAssetsRoot/\ReViseAppendixFolder{#1}/crop/ODTSR.png}
      {g}{ODTSR~\cite{fang2026odtsr}}{2}{1}

    \ReViseAppendixTile
      {\ReViseAppendixAssetsRoot/\ReViseAppendixFolder{#1}/crop/Zours.png}
      {h}{Ours}{3}{1}

  \end{tikzpicture}%
  \endgroup
}

\newcommand{\ReViseAppendixRow}[8]{%
  \noindent\ReViseAppendix{#1}{#2}{#3}{#4}{#5}{#6}{#7}{#8}\par
}
\newcommand{\ReViseAppendixRowGap}{\vskip5pt\nointerlineskip}

\begin{supplementdisplay}{figure}
  \ReViseAppendixRow{Image__034}{20261114_145318_717019_c1d187}{512}{512}{284}{384}{140}{70}
  \ReViseAppendixRowGap
  \ReViseAppendixRow{049}{20261111_211343_997681_d7a241}{512}{512}{285}{201}{128}{128}
  \ReViseAppendixRowGap
  \ReViseAppendixRow{070}{20261111_211620_363297_920b45}{512}{512}{161}{219}{128}{128}
  \caption{\textbf{Additional visual comparisons on the ScreenSR dataset.}
    Red boxes indicate the regions enlarged in (a)--(h).
    Panel (a) shows GT patches in the top two rows and the LQ patch in the bottom row.}
  \label{fig:supp_visual_first}
\end{supplementdisplay}

\begin{supplementdisplay}{figure}
  \ReViseAppendixRow{Canon_010_LR4}{20261111_211848_850593_c17198}{512}{512}{377}{349}{128}{128}
  \vskip12pt\nointerlineskip
  \ReViseAppendixRow{Canon_045_LR4}{20261111_212538_955061_0c78a6}{512}{512}{249}{94}{128}{128}
  \vskip12pt\nointerlineskip
  \ReViseAppendixRow{Canon_048_LR4}{20261111_212640_261677_988a22}{512}{512}{239}{448}{64}{64}
  \caption{\textbf{Additional visual comparisons on the RealSR dataset.}
    Red boxes indicate the regions enlarged in (a)--(h).
    Panel (a) shows GT patches in the top two rows and the LQ patch in the bottom row.}
  \label{fig:supp_visual_canon}
\end{supplementdisplay}

\clearpage
\makeatletter
\global\advance\textheight 80pt
\global\advance\topmargin -40pt
\global\vsize\textheight
\global\@colht\textheight
\global\@colroom\textheight
\makeatother

\begin{supplementdisplay}{figure}
  \ReViseAppendixRow{DrealSR__sony_49_x1}{20261114_153704_895164_1d549f}{512}{512}{241}{281}{100}{50}
  \ReViseAppendixRowGap
  \ReViseAppendixRow{RealPhoto60_06}{20261124_172331_195419_abb95e}{1024}{1024}{293}{258}{487}{487}
  \caption{\textbf{Additional visual comparisons on the DRealSR dataset (top) and RealPhoto60 (bottom).}
    Red boxes indicate the regions enlarged in (a)--(h).
    Panel (a) shows the GT patch in the top row and the LQ patch in the bottom row.}
  \label{fig:supp_visual_drealsr_realphoto}
\end{supplementdisplay}

\begin{supplementdisplay}{figure}
  \ReViseAppendixRow{Huawei_case63_r03_c05}{20261124_133023_019095_69408b}{512}{512}{51}{422}{78}{78}
  \ReViseAppendixRowGap
  \ReViseAppendixRow{1124_02}{20261124_175918_323738_1d848e}{1099}{1099}{422}{458}{223}{223}
  \caption{\textbf{Additional visual comparisons on real-world smartphone photographs.}
    Red boxes indicate the regions enlarged in (a)--(h).
    Panel (a) shows LQ patches in both rows.}
  \label{fig:supp_visual_huawei_1124}
\end{supplementdisplay}

\endgroup

\end{document}